\documentclass[10pt,twocolumn,letterpaper]{article}

\usepackage[pagenumbers]{cvpr} 
\usepackage{amsmath,amssymb,booktabs,graphicx}
\definecolor{cvprblue}{rgb}{0.21,0.49,0.74}
\usepackage[pagebackref,breaklinks,colorlinks,allcolors=cvprblue]{hyperref}
\usepackage{comment}
\usepackage{booktabs}
\usepackage{multirow}
\usepackage{graphicx}
\def\confName{CVPR}
\def\confYear{2027}

\title{D-CMEG: Learning Deformable Cross-Modal Emotion Graphs for Talking Head Emotion Editing}

\author{
    Haijie Yang\textsuperscript{1},
    Jindi Bao\textsuperscript{1},
    Hongliang Zhang\textsuperscript{1},
    Yu Zheng\textsuperscript{1}, \\
    Dongfang Wang\textsuperscript{1},
    Jian Bi\textsuperscript{1},
    Fuji Yang \textsuperscript{2},
    Yixuan Dong\textsuperscript{2},\\
    \textsuperscript{1}Nanjing University of Science and Technology\\
    \textsuperscript{2}Tsientang Institute for Advanced Study\\
}

\begin{document}
\maketitle
\begin{abstract}
Talking head emotion editing aims to modify facial expressions toward a desired emotion while preserving the speaker's identity and speech-driven articulation.
Existing cross-modal approaches lack explicit geometric organization of emotion categories and intensity levels, limiting the distinctiveness and graded control of facial expressions.
We propose D-CMEG, a framework that learns deformable cross-modal emotion graphs for talking head emotion editing. Coupled audio and visual graphs represent emotion categories and intensity levels as learnable nodes, with node differences encoding transitions between emotional states. Their geometry adapts through category-specific directions and nonuniform intensity intervals, while a cross-modal mapping translates audio feature transitions into facial expression transitions. The resulting graph-based transformations guide expression prediction, connecting the learned emotion geometry to video generation.
This formulation organizes pairwise emotion transformations within a shared structure while accommodating modality-specific variations, supporting more discriminative emotion editing and finer control over expression intensity.
Extensive experiments on the MEAD and CREMA-D datasets demonstrate that D-CMEG improves emotion accuracy by 15.22\% and 44.93\%, respectively, over state-of-the-art methods.
\end{abstract}

\section{Introduction}
\label{sec:introduction}

Audio-driven talking head generation \cite{chen2020talking,das2020speech,wang2022one,yang2022face2face,zhong2023identity} has made substantial progress in recent years, enabling applications in virtual human interaction, film production, and gaming. Recent research has increasingly focused on emotional talking head generation \cite{gan2023efficient,ji2022eamm,ki2025float, yang2024consistentavatar,bao2025svd}, introducing emotion control through emotional prompts, reference videos, or other conditions. However, accurately conveying a desired emotion and controlling its intensity remain challenging. Effective emotion editing needs both a recognizable target category and controllable expression intensity, two capabilities essential for believable virtual agents.

Recent emotional talking head methods primarily derive emotion from discrete labels, emotional speech, or expressive visual references. Label-based approaches \cite{gan2023efficient,goyal2023emotionally,liu2025moee,sun2023continuously} typically rely on a finite set of predefined emotion categories. Although they can produce distinguishable emotional expressions, their discrete conditioning provides limited control over the continuous intensity of an emotion. Audio-based methods \cite{dai2025emohuman,ki2025float,liu2025moee,shen2024emotalker,shen2025emohead,ji2022eamm,tian2024emo}, meanwhile, must disentangle emotional cues from speech content. For example, EVP~\cite{evp} separates speech into content and emotion representations, but imperfect disentanglement can make emotion-controlled synthesis unstable when emotion is inferred solely from speech. Reference-based methods \cite{ji2022eamm,liu2025moee,tan2024edtalk,wang2025emotivetalk}, can preserve stronger expressive characteristics by using an expressive facial image or video, but they often require carefully selected reference inputs and additional preprocessing, which limits their flexibility. EAMM~\cite{ji2022eamm} models emotional motion from an emotion-source video, whereas EDTalk~\cite{tan2024edtalk} disentangles mouth motion, head pose, and emotional expression into separate latent spaces. More recently, C-MET \cite{choi2026cross} learns cross-modal emotion transfer by mapping differences between audio emotion features to differences between visual expression features, while supporting intensity control. However, the geometric relationships among emotion categories and intensity levels remain implicit in its learned transfer function. Without explicitly organizing these relationships, the model may struggle to learn clearly separated category directions and consistent intensity intervals.
These considerations lead us to ask whether a geometric structure can jointly represent changes in emotion category and an explicit ordering of emotion intensity. A graph offers a natural formulation: different category directions capture distinct emotional variations, while ordered nodes along each direction represent increasing intensity. Starting from a regular configuration, this structure can deform to learn category-dependent directions and nonuniform intensity intervals. 

To address the aforementioned challenges, we propose D-CMEG, a framework for learning deformable cross-modal emotion graphs for talking head emotion editing. Our central idea is to represent emotional transitions as displacements between shared category-and-intensity prototypes, with a separate geometric realization in the audio and visual spaces. Each graph contains nodes for emotional states. Starting from regularly spaced configurations, the graphs learn category directions and nonuniform intensity intervals from training data. To connect the two graphs, we learn a cross-modal mapping supervised by corresponding states and their pairwise displacements. The mapping relates audio feature transitions to facial expression transitions while allowing the two graphs to deform differently. We ground the graph prototypes in speech emotion representations and disentangled visual expression coefficients. Audio graph displacements and their mapped visual counterparts are projected into a structural correction, which is added to the observed audio feature difference to condition expression prediction. Graph learning therefore participates directly in generation. The resulting formulation separates two roles: references provide observed emotional variation, and graph displacements provide a shared category-and-intensity organization. This provides a shared representation of transitions between emotion states while allowing the audio and visual graphs to retain modality-specific geometries. The contributions of our work can be summarized as follows:
\begin{itemize}
    \item We introduce deformable audio and visual emotion graphs that explicitly organize category directions and ordered intensity states.
    \item We develop a cross-modal mapping of emotional states and transitions, and incorporate graph displacements into expression prediction to guide emotion editing.
    \item Experiments on MEAD and CREMA-D demonstrate relative improvements in emotion accuracy of 15.22\% and 44.93\%, respectively.
\end{itemize}

\begin{figure*}[t]
  \centering
   \includegraphics[width=\linewidth]{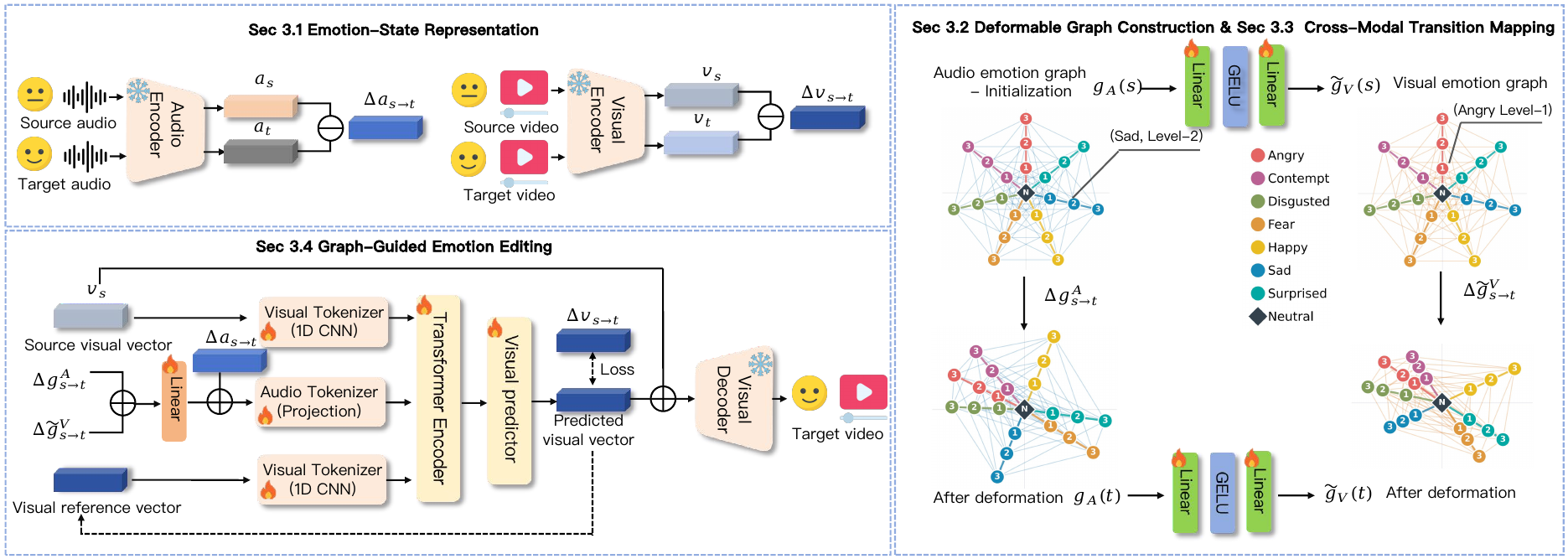}
\caption{Overview of D-CMEG. Pretrained audio and visual encoders extract emotion-state representations to supervise two independently learned deformable emotion graphs. Each graph organizes emotion categories along learnable directions and intensity levels at ordered, nonuniform intervals. A nonlinear mapping establishes cross-modal correspondence between graph nodes. Audio graph displacements and their mapped visual counterparts jointly refine the observed audio transition, guiding a Transformer connector to predict visual expression displacements, which are added to the source expressions and decoded by the pretrained generator to synthesize the edited video.}
   \label{fig:pipeline}
\end{figure*}

\section{Related Work}
\subsection{Audio-driven Talking Head Generation}

Audio-driven talking head generation aims to animate a reference portrait from speech while preserving identity and maintaining audio--visual synchronization. Early efforts primarily emphasize accurate lip motion. Wav2Lip~\cite{prajwal2020lip}, for example, uses a pretrained lip synchronization expert to supervise speech-aligned mouth synthesis. Subsequent methods extend animation beyond the mouth by modeling facial dynamics and head movements through intermediate motion representations. MakeItTalk~\cite{zhou2020makelttalk} separates speaker-related characteristics from speech content to predict facial landmarks, while Audio2Head~\cite{wang2021audio2head} models audio-driven head motion and facial animation. SadTalker~\cite{zhang2023sadtalker} predicts 3D expression and head pose coefficients from speech to animate a single portrait. These representations provide a bridge between acoustic signals and facial motion, supporting animation across different identities.
Another line of research improves motion control through disentangled representations. EDTalk~\cite{tan2024edtalk} separates mouth motion, head pose, and emotional expression into distinct latent spaces, allowing these components to be controlled individually. Such disentanglement provides a useful foundation for emotion editing while retaining speech-driven articulation. Building on this foundation, our work focuses on explicitly organizing relationships among emotional states. We learn deformable audio and visual emotion graphs to represent category directions and intensity intervals, and use their cross-modal transitions to guide emotion editing.

\subsection{Emotional Talking Head Generation}

Emotional talking head generation aims to produce speech-driven facial motion with controllable emotional expressions. Label-conditioned approaches, such as EAT~\cite{gan2023efficient}, provide a simple mechanism for controlling predefined emotion categories, but the discrete conditioning offers limited representation of fine-grained or continuously varying emotional intensity. Audio-driven methods infer emotion directly from speech, which makes the emotional signal convenient to obtain but also introduces entanglement between speech content, articulation, and emotional cues. Reference-based methods use expressive images or videos to provide stronger facial evidence. EAMM~\cite{ji2022eamm} transfers emotional motion from an emotion-source video, while EDTalk~\cite{tan2024edtalk} disentangles mouth motion, head pose, and emotional expression into separate latent spaces. Recent approaches further explore richer emotion representations. MoEE~\cite{liu2025moee} employs a mixture of emotion experts to model multiple emotional patterns. C-MET~\cite{choi2026cross} learns to map differences between audio emotion features to differences between visual expression features, enabling emotion editing and intensity control. However, its category and intensity relationships remain implicit in the learned transfer function, the learned transition space may not provide a consistent basis for distinguishing similar emotions or producing graded expressions. Our method addresses this issue by introducing deformable cross-modal emotion graphs. Emotion categories and intensity levels are represented as structured nodes in modality-specific audio and visual spaces. 

\section{Method}

Given source and target audio--visual pairs, D-CMEG learns to transfer an emotional transition from the audio space to the facial expression space and represents emotion categories and intensity levels as nodes in separate deformable audio and visual graphs, the method framework diagram is shown in Fig. \ref{fig:pipeline}. Their node displacements are related through a cross-modal mapping and injected into the expression connector to guide emotion editing.
\subsection{Emotion-State Representation}
\label{sec:emotion_state}

We define an emotional state as $s=(e,\ell)$, where $e$ denotes the emotion category and $\ell$ denotes its intensity level. Following the annotations of MEAD\cite{mead}, the state set $\mathcal{S}$ contains one neutral state and three intensity levels for each of the seven non-neutral categories, yielding $|\mathcal{S}|=22$. These state identities establish a semantic correspondence between the audio and visual modalities, while their feature representations are extracted independently.

\noindent\textbf{Audio representation.}
We adopt the pretrained emotion2vec+large encoder~\cite{ma2024emotion2vec}, denoted by $E_A$, to extract utterance-level emotion features. Following C-MET~\cite{choi2026cross}, we select $K=10$ speech references associated with each emotional state. Let $\mathcal{A}_s=\{A_s^{(k)}\}_{k=1}^{K}$ denote the reference set for state $s$. We average their encoded features to obtain the audio state descriptor:
\begin{equation}
    a_s=\operatorname{Mean}_{k}
    \left(E_A(A_s^{(k)})\right),
    \qquad a_s\in\mathbb{R}^{1024}.
\end{equation}
The target descriptor $a_t$ is computed analogously from $\mathcal{A}_t$. Their difference defines the observed audio transition:
\begin{equation}
    \Delta a_{s\rightarrow t}=a_t-a_s.
\end{equation}

\noindent\textbf{Visual representation.}
We adopt the pretrained expression encoder of EDTalk~\cite{tan2024edtalk}, denoted by $E_V$, to extract 10-dimensional facial expression coefficients. For each emotional state $s$, we also sample $K=10$ reference videos from the same speaker, forming $\mathcal{V}_s=\{V_s^{(k)}\}_{k=1}^{K}$, where $k$ indexes the reference videos. Shorter expression sequences are extended by repetition to match the longest sequence within each reference set. We then average the length-adjusted sequences frame-wise:
\begin{equation}
    X_s[\tau]
    =
    \operatorname{Mean}_{k}
    \left(E_V(V_s^{(k)})[\tau]\right),
\end{equation}
where $\tau$ denotes the frame index and the encoded sequences are understood to be length-adjusted before averaging. The target sequence $X_t$ is constructed analogously. Both averaged sequences are truncated to their shared length $L$, yielding $X_s,X_t\in\mathbb{R}^{L\times10}$. Since each visual graph node represents an emotional state with a single 10-dimensional prototype, we temporally average the expression sequences to obtain state-level supervision vectors:
\begin{equation}
    v_s=
    \operatorname{Mean}_{\tau}
    \left(X_s[\tau]\right),
    \qquad
    v_t=
    \operatorname{Mean}_{\tau}
    \left(X_t[\tau]\right).
\end{equation}
The observed visual transition is:
\begin{equation}
    \Delta v_{s\rightarrow t}
    =
    v_t-v_s.
\end{equation}
The descriptors $v_s$ and $v_t$ supervise the corresponding visual graph nodes. 

\subsection{Deformable Graph Construction}
\label{sec:graph_construction}

The state descriptors defined in Sec.~\ref{sec:emotion_state} provide observations of emotional states, but do not explicitly organize their categorical and ordinal relationships. We therefore construct an audio emotion graph $G_A$ and a visual emotion graph $G_V$ over the shared state set $\mathcal{S}$. Each node represents an emotion--intensity state, and a directed edge represents the displacement between two nodes. The two graphs share semantic node identities while learning independent geometric configurations.

\noindent\textbf{Ordered node parameterization.}
Let $g_m(s)\in\mathbb{R}^{d_m}$ denote the prototype of state $s$ in modality $m\in{A,V}$, where $d_A=32$ is the dimension of a compact latent space obtained by projecting the original 1024-dimensional audio descriptors through a learnable mapping, and $d_V=10$ retains the original dimensionality of the visual expression coefficients. For each modality, we learn a reference center $c_m$, a category direction $u_{m,e}$, and three intensity increments $\delta_{m,e,\ell}$. The neutral node is represented by $c_m$, while each non-neutral state is parameterized as:
\begin{equation}
    g_m(e,\ell)
    =
    c_m+r_{m,e,\ell}
    \frac{u_{m,e}}{\|u_{m,e}\|_2},
\end{equation}
where the radius is the sum of positive increments:
\begin{equation}
    r_{m,e,\ell}
    =
    \sum_{q=1}^{\ell}
    \left(
    \operatorname{softplus}(\delta_{m,e,q})
    +\epsilon
    \right).
\end{equation}
Here, $\epsilon>0$ is a small constant. This parameterization ensures
$r_{m,e,1}<r_{m,e,2}<r_{m,e,3}$ while allowing the intervals between consecutive levels to vary. The three intensity prototypes of each category lie on a shared ray, with higher annotated intensity levels assigned larger distances from the neutral center.

\noindent\textbf{Regular initialization and deformation.}
We initialize each center at the origin and the seven category directions as the vertices of a regular simplex. For a regular simplex with $n$ vertices centered at the origin, the unit directions toward distinct vertices satisfy:
\begin{equation}
    \left\langle
    \bar{u}_{m,e},\bar{u}_{m,e'}
    \right\rangle
    =-\frac{1}{n-1}
    =-\frac{1}{6},
    \qquad e\neq e',
\end{equation}
where $\bar{u}_{m,e}=u_{m,e}/\|u_{m,e}\|_2$ and $n=7$ in our setting. All intensity increments are initialized to the same value $h$, yielding initial radii $h$, $2h$, and $3h$. Thus, categories initially have equal angular separation and uniform intensity intervals. During training, the centers, category directions, and intensity increments are optimized independently in each modality. The resulting deformation accommodates category-dependent directions and nonuniform intensity intervals while preserving within-category ordering.

\noindent\textbf{Data-grounded graph geometry.}
To connect the audio graph to the descriptors $a_s$, we introduce a learnable projection $\phi_A:\mathbb{R}^{1024}\rightarrow\mathbb{R}^{d_A}$. The visual descriptors $v_s$ already lie in the 10-dimensional expression space and require no additional projection. The observations associated with state $s$ are therefore:
\begin{equation}
    z_A(s)=\phi_A(a_s),
    \qquad
    z_V(s)=v_s.
\end{equation}
These observations supervise their corresponding prototypes through distance-based state classification and descriptor-to-prototype matching. A category separation regularizer discourages different category directions from collapsing onto one another. The associated objectives are detailed in Supplementary Material.

For any source--target state pair $(s,t)$, the graph transition is defined as:
\begin{equation}
    \Delta g^m_{s\rightarrow t}
    =
    g_m(t)-g_m(s).
\end{equation}
Transitions between arbitrary states are thus derived from a shared set of prototypes. Their directions and magnitudes can differ across the audio and visual graphs.

\subsection{Cross-Modal Transition Mapping}
\label{sec:transition_mapping}

The audio and visual graphs share state identities,
but their independently learned geometries may exhibit
different category directions and intensity intervals.
We therefore learn a nonlinear mapping
$F:\mathbb{R}^{d_A}\rightarrow\mathbb{R}^{d_V}$
to relate corresponding states and transitions across
modalities, without requiring the two spaces to preserve
the same distances.

\noindent\textbf{Node correspondence.}
We implement $F$ as a two-layer multilayer perceptron with
a GELU activation. For each state $s\in\mathcal{S}$, the
mapped audio prototype is:
\begin{equation}
    \widetilde{g}_V(s)=F(g_A(s)).
\end{equation}
We supervise this representation using the corresponding
visual prototype $g_V(s)$, establishing a shared semantic
correspondence between the two graph spaces. The visual
prototypes serve as targets with stopped gradients for
this mapping objective, while their geometry is learned
through the visual state supervision.

\noindent\textbf{Transition correspondence.}
Matching individual nodes alone does not explicitly
supervise the displacements used for emotion editing.
We therefore also align transitions between all distinct
state pairs. For a source state $s$ and a target state $t$,
the mapped audio transition is:
\begin{equation}
    \widetilde{\Delta g}^{V}_{s\rightarrow t}
    =
    F(g_A(t))-F(g_A(s)),
\end{equation}
which is supervised by the visual graph displacement:
\begin{equation}
    \Delta g^{V}_{s\rightarrow t}
    =
    g_V(t)-g_V(s).
\end{equation}
Since $F$ is nonlinear, we map the endpoint prototypes
before computing their difference, rather than applying
$F$ directly to the audio displacement. This construction
also preserves reversal consistency:
$\widetilde{\Delta g}^{V}_{t\rightarrow s}
=-\widetilde{\Delta g}^{V}_{s\rightarrow t}$.


\subsection{Graph-Guided Emotion Editing}
\label{sec:graph_guided_editing}

We concatenate the audio graph displacement with its mapped
visual displacement and project them into the original
audio feature space:
\begin{equation}
    c_{s\rightarrow t}
    =
    W\left[
    \Delta g^{A}_{s\rightarrow t}
    \,\Vert\,
    \widetilde{\Delta g}^{V}_{s\rightarrow t}
    \right],
\end{equation}
where $\Vert$ denotes concatenation and
$W:\mathbb{R}^{d_A+d_V}\rightarrow\mathbb{R}^{1024}$
is a learnable bias-free linear projection.
The correction combines the audio graph displacement
with its mapped counterpart in the visual expression
space. The visual graph supervises this mapping rather
than directly supplying its displacement to the connector.
The resulting 1024-dimensional correction is added
to the observed audio difference:
\begin{equation}
    d_{s\rightarrow t}
    =
    \Delta a_{s\rightarrow t}+c_{s\rightarrow t}.
\end{equation}
Here, $\Delta a_{s\rightarrow t}$ captures variation in the
selected audio references, while $c_{s\rightarrow t}$
encodes a shared structural correction for the state pair
$(s,t)$. Their sum serves as the audio condition for
the expression connector.

\noindent\textbf{Visual transition prediction.}
We retain the audio
projection tokenizer, shared 1D CNN visual tokenizer,
Transformer encoder, and visual prediction head.
For a $T$-frame source expression window
$X_s^{(b)}\in\mathbb{R}^{T\times10}$, the connector
$\mathcal{C}$ predicts an expression displacement:
\begin{equation}
    \widehat{\Delta X}^{(b)}_{s\rightarrow t}
    =
    \mathcal{C}
    \left(r^{(b)},d_{s\rightarrow t},X_s^{(b)}\right),
\end{equation}
where $b$ indexes prediction windows and $r^{(b)}$ denotes
the preceding visual transition reference. The tokenizers
project the audio condition, source expression, and
transition reference into the Transformer representation
space. We use $T=5$ in our implementation.

During training, the preceding ground-truth transition
provides the reference, with zero padding when insufficient
history is available. During inference, the reference is
initialized to zero and subsequently updated using the
previously predicted transition. The edited expression
window is obtained by addition:
\begin{equation}
    \widehat{X}_t^{(b)}
    =
    X_s^{(b)}
    +
    \widehat{\Delta X}^{(b)}_{s\rightarrow t}.
\end{equation}

\noindent\textbf{Video synthesis.}
We concatenate the predicted expression windows and use
the pretrained EDTalk generator~\cite{tan2024edtalk} to
synthesize the edited video. For frame $\tau$,
\begin{equation}
    \widehat{I}_t[\tau]
    =
    \mathcal{D}
    \left(
    I_{\mathrm{ref}},
    \alpha_{\mathrm{lip}}[\tau],
    \alpha_{\mathrm{pose}}[\tau],
    \widehat{X}_t[\tau]
    \right),
\end{equation}
where $I_{\mathrm{ref}}$ supplies the identity,
$\alpha_{\mathrm{lip}}$ is obtained from the driving speech,
and $\alpha_{\mathrm{pose}}$ is extracted from the designated
pose-driving video. The graph branch modifies the expression
prediction condition, while the lip and pose driving paths
are retained.

\begin{table*}[t]
    \centering
    \caption{Quantitative comparison with state-of-the-art methods and ablation studies. For the talking head emotion editing task, emotion accuracy $\mathrm{Acc}_{\mathrm{emo}}$ is the most important metric. Best and second-best results are shown in \textbf{bold} and \underline{underline}.}
    \label{tab:quantitative_comparison}
    \renewcommand{\arraystretch}{1.15}
    \setlength{\tabcolsep}{5pt}
    \resizebox{0.9\textwidth}{!}{
    \begin{tabular}{l|c|ccccc|ccccc}
        \toprule
        \multirow{2}{*}{Method}
        & \multirow{2}{*}{\shortstack{Emotion\\Source Type}}
        & \multicolumn{5}{c|}{MEAD}
        & \multicolumn{5}{c}{CREMA-D} \\
        & & AITV$(s)\downarrow$
        & FID$\downarrow$
        & FVD$\downarrow$
        & $\mathrm{Sync}_{\mathrm{conf}}\uparrow$
        & $\mathrm{Acc}_{\mathrm{emo}}\uparrow$
        & AITV(s)$\downarrow$
        & FID$\downarrow$
        & FVD$\downarrow$
        & $\mathrm{Sync}_{\mathrm{conf}}\uparrow$
        & $\mathrm{Acc}_{\mathrm{emo}}\uparrow$ \\
        \midrule
        EAMM~\cite{ji2022eamm}
        & Images
        & 3.745 & 161.602 & 474.446 & 6.0609 & 18.81
        & 6.481 & 206.168 & 628.344 & 4.1134 & 19.15 \\

        EAT~\cite{gan2023efficient}
        & Label
        & 12.575 & 90.974 & 330.722 & \underline{8.0528} & 41.56
        & 8.055 & 50.855 & 320.795 & 5.9862 & 39.97 \\

        EDTalk~\cite{tan2024edtalk}
        & Images
        & 2.827 & 76.423 & 293.904
        & \textbf{8.0529} & 41.99
        & 1.590 & \underline{42.376} & 288.162
        & \textbf{6.3569} & 29.69 \\

        FLOAT~\cite{ki2025float}
        & Audio
        & \textbf{1.434} & 92.799 & 368.081 & 7.1632 & 13.21
        & \textbf{0.846} & 52.933 & 365.770 & 4.9860 & 29.11 \\
        
        C-MET~\cite{choi2026cross}
        & Audio
        & \underline{2.643} & 90.804
        & 329.862 & 7.9996 & 55.91
        & \underline{1.561} & 50.028
        & 309.828 & \underline{6.2887}
        & 43.47 \\
        \midrule
        w/o Graph
        & Audio
        & 2.766 & 82.201 & 291.281 & 7.9023 & 56.37
        & 1.903 & 48.842 & 273.301 & 6.1840 & \underline{52.31} \\
        Fixed Geometry
        & Audio
        & 3.232 & \textbf{72.396} & \textbf{264.562} & 7.9143 & \underline{56.55}
        & 2.319 & \textbf{40.182} & \textbf{236.145} & 6.2486 & 45.13 \\
        w/o Ordered Radii &Audio
        & 3.364 & 77.305 & \underline{282.525} & 7.9472 & 53.18
        & 2.503 & 48.377 & 264.782 & 6.2102 & 51.06 \\
        Ours
        & Audio
        & 3.425& \underline{76.014} & 289.400 & 7.7639 & \textbf{64.42}
        & 2.544 & 49.637 & \underline{263.943} & 6.1637 & \textbf{63.00} \\
        \bottomrule
    \end{tabular}
    }
\end{table*}

\section{Experiment}
\subsection{Experimental Settings}
\noindent\textbf{Implementation Details.}
We use pretrained emotion2vec+large~\cite{ma2024emotion2vec}
and the encoder and generator of
EDTalk~\cite{tan2024edtalk} for audio encoding, visual
encoding, and video synthesis, respectively.
The expression connector uses a four-layer Transformer
encoder with four attention heads, a token dimension of
1024, a feed-forward dimension of 1024, and a dropout rate
of 0.1. Both the source expression window and the preceding
transition reference contain $T=5$ frames.
Each modality-specific graph contains 22 nodes, with
audio and visual prototype dimensions of 32 and 10,
respectively. 
We implement D-CMEG in PyTorch and train the connector
and graph modules from scratch using AdamW \cite{adamw}, with a
learning rate of $10^{-4}$, a weight decay of $10^{-5}$,
and a batch size of 128. We train the model on a single NVIDIA GeForce RTX 3090 GPU.

\noindent\textbf{Datasets.}
We train D-CMEG on the MEAD~\cite{mead} training
set and evaluate it on the MEAD test
set and CREMA-D~\cite{crema}.
MEAD provides emotional audio-visual recordings
with eight emotion categories and three intensity
levels for each non-neutral category, supporting
the learning and evaluation of category-specific
and intensity-dependent emotion transitions.
CREMA-D provides additional speaker identities
and recording conditions for evaluating
cross-dataset generalization.
We follow the preprocessing protocol of
EDTalk~\cite{tan2024edtalk}, cropping and resizing
facial frames to $256\times256$.
Audio is resampled to 16\,kHz, and Mel-spectrograms
are computed with a window size of 800 samples
and a hop size of 200 samples.

\noindent\textbf{Comparison Settings.}
We evaluate emotion editing from neutral talking
face videos while preserving identity and
speech-driven articulation. We measure visual quality using Fr\'echet
Inception Distance (FID)\cite{FID}, video-level distribution
similarity using Fr\'echet Video Distance (FVD)\cite{fvd},
and audio-visual synchronization using the
SyncNet confidence score \cite{SyncNet}.
Emotion accuracy, denoted by
$\mathrm{Acc}_{\mathrm{emo}}$, is computed using
Emotion-FAN \cite{emotionfan} fine-tuned on each benchmark.
We also report the average inference time per
video (AITV) to assess computational efficiency.
We compare D-CMEG with representative methods
using different emotion control signals:
(1) the label-based method EAT~\cite{gan2023efficient};
(2) the visual-reference-based methods
EAMM~\cite{ji2022eamm} and EDTalk~\cite{tan2024edtalk};
(3) the audio-based method FLOAT~\cite{ki2025float};
and C-MET~\cite{choi2026cross}.
We use the EDTalk-A variant and refer to it
as EDTalk throughout the experiments.

\subsection{Experimental Results}

\paragraph{Quantitative Results.}
Tab.~\ref{tab:quantitative_comparison} compares our method with representative image-, label-, and audio-conditioned approaches. Our method achieves the highest emotion accuracy on both datasets. We attribute this advantage in part to our graph-based representation, which explicitly organizes emotion categories and intensity levels as structured prototypes. Displacements between these prototypes encode emotional transitions and are incorporated into the audio condition to guide expression prediction. The improvement over C-MET, the competitive baseline in emotion accuracy, is particularly pronounced on CREMA-D, indicating that this advantage persists across both evaluation datasets.
Compared with contemporary state-of-the-art methods (excluding the ablation variants), our method also achieves the lowest FVD on both datasets, suggesting that its generated videos better match the real-video distribution under this metric. It achieves the best FID on MEAD and the lowest FID among audio-driven methods on CREMA-D, indicating that the emotion-accuracy gains are accompanied by competitive visual quality.

\begin{figure}[t]
  \centering
   \includegraphics[width=0.95\linewidth]{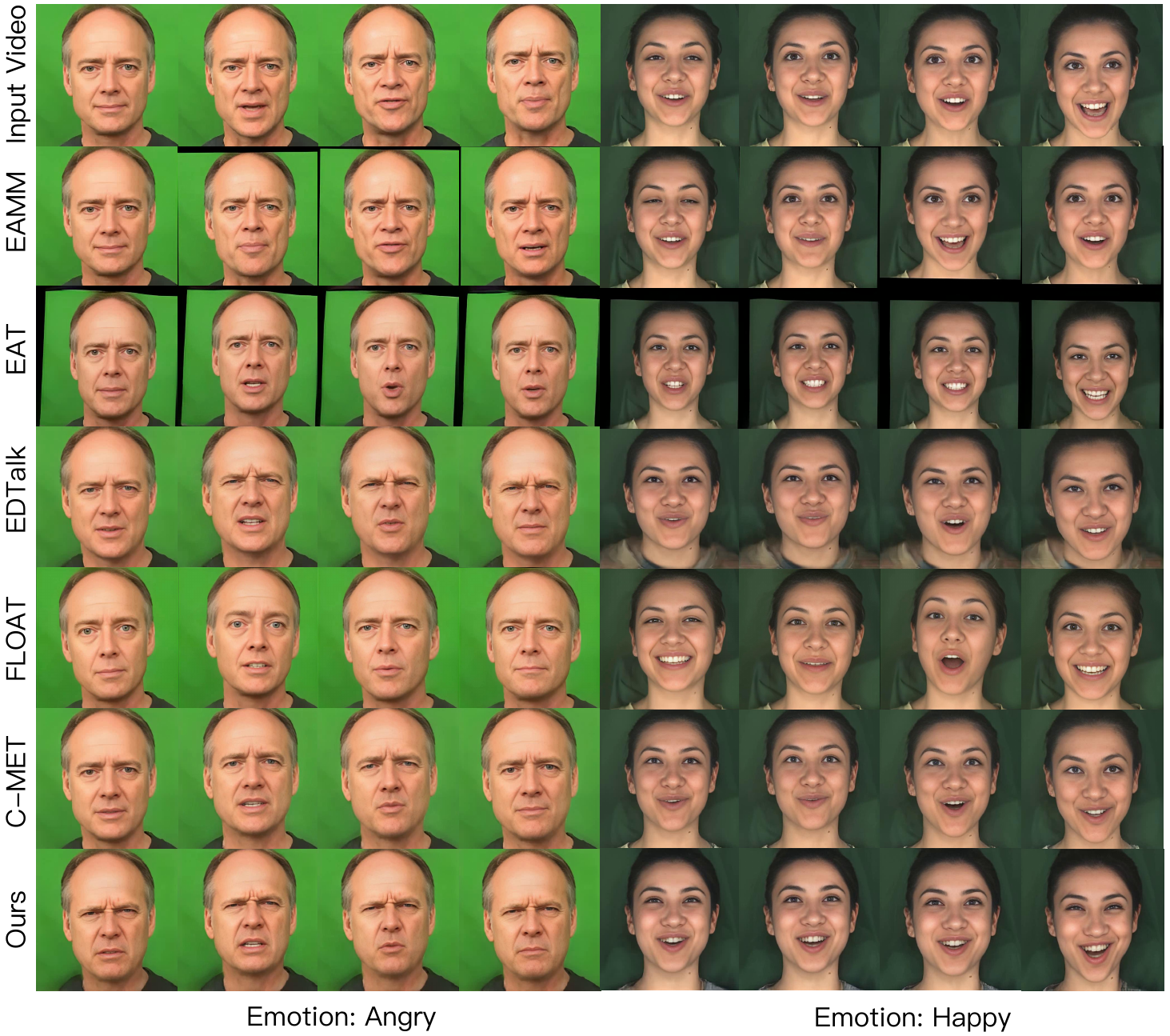}
   \caption{Qualitative comparison of talking head emotion editing. D-CMEG produces more pronounced and recognizable target expressions while preserving speech-driven mouth movements.}
   \label{fig:qualitative}
\end{figure}

\begin{figure}[h]
  \centering
   \includegraphics[width=0.95\linewidth]{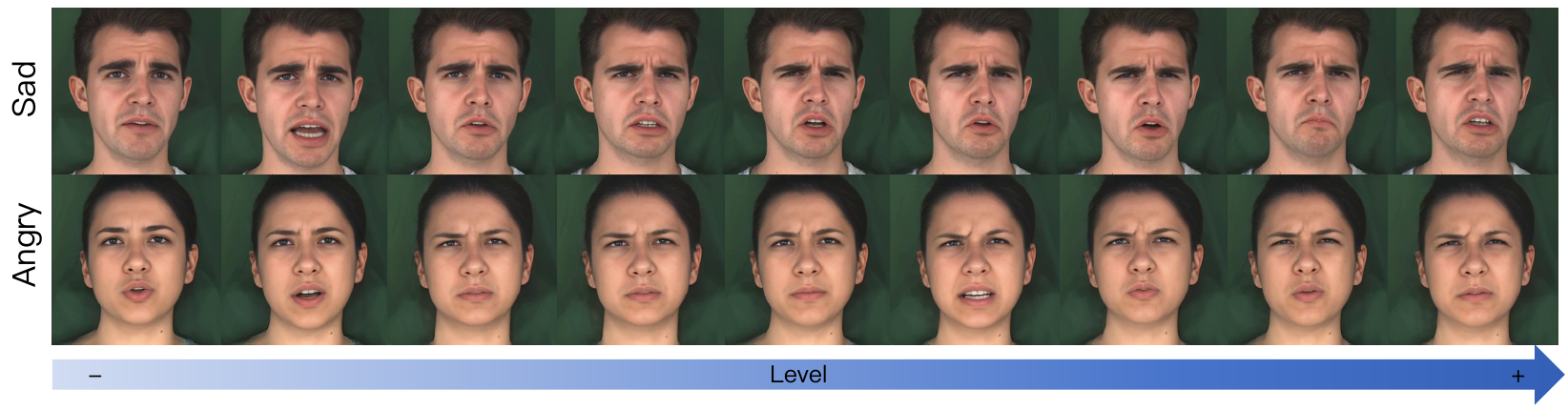}
\caption{Continuous emotion editing with D-CMEG. From left to right, sadness and anger gradually intensify.}
   \label{fig:continuous_editing}
\end{figure}

\noindent\textbf{Qualitative Results.}
Fig. \ref{fig:qualitative} presents a qualitative comparison of emotion editing results using neutral talking face videos as input. In the \textit{angry} examples, our method generates furrowed brows and narrowed eyes, making the expression of anger more recognizable. In the \textit{happy} examples, upward-curving lower eyelids and raised mouth corners convey a more distinct sense of happiness. These coordinated changes across facial regions strengthen emotional expressiveness while maintaining good audio--lip synchronization. The results suggest that our graph-guided transitions support clear emotional expressions while preserving speech-driven articulation. 
We obtain intermediate editing conditions by interpolating audio conditions and learned graph nodes without additional training. Fig.~\ref{fig:continuous_editing} presents examples of within-category intensity variation, showing progressively stronger expressions for sadness and anger across the illustrated conditions.

\noindent\textbf{User Study.}
We evaluate perceptual preferences for D-CMEG and competing methods along three dimensions: emotional expressiveness, visual quality, and audio-lip synchronization. 30 participants select their preferred video for each criterion, considering how clearly the facial expressions convey the target emotion, how realistic the generated video appears, and how closely the mouth movements match the speech. Preference rates are reported in Tab. \ref{tab:user_study}. These findings demonstrate that our method is more effective at editing facial expressions to align with target emotions, while maintaining high visual fidelity and lip synchronization as perceived by humans.

\begin{table}[h]
    \centering
    \caption{User preference rates (\%) for emotional expressiveness, visual quality, and lip synchronization.}
    \label{tab:user_study}
    \resizebox{0.7\linewidth}{!}{
    \begin{tabular}{lccc}
        \toprule
        Method & Emotion $\uparrow$ & Quality $\uparrow$ & Lip Sync $\uparrow$ \\
        \midrule
        EAMM\cite{ji2022eamm}    & 6.67\% & 20\% & 16.67\% \\
        EAT\cite{gan2023efficient}     & 3.33\% & 0\% & 13.33\%\\
        EDTalk\cite{tan2024edtalk}  & 16.67\% & 13.33\% & \textbf{23.33}\% \\
        FLOAT\cite{ki2025float}   & 6.67\% & \textbf{26.67} \% & 13.33\% \\
        C-MET\cite{choi2026cross}   & 20\% & 13.33\% & 16.67\% \\
        \midrule
        Ours & \textbf{46.67\%}  & \textbf{26.67\%} & 16.67\% \\
        \bottomrule
    \end{tabular}}
\end{table}
\subsection{Ablation Study}
\begin{figure}[h]
  \centering
   \includegraphics[width=\linewidth]{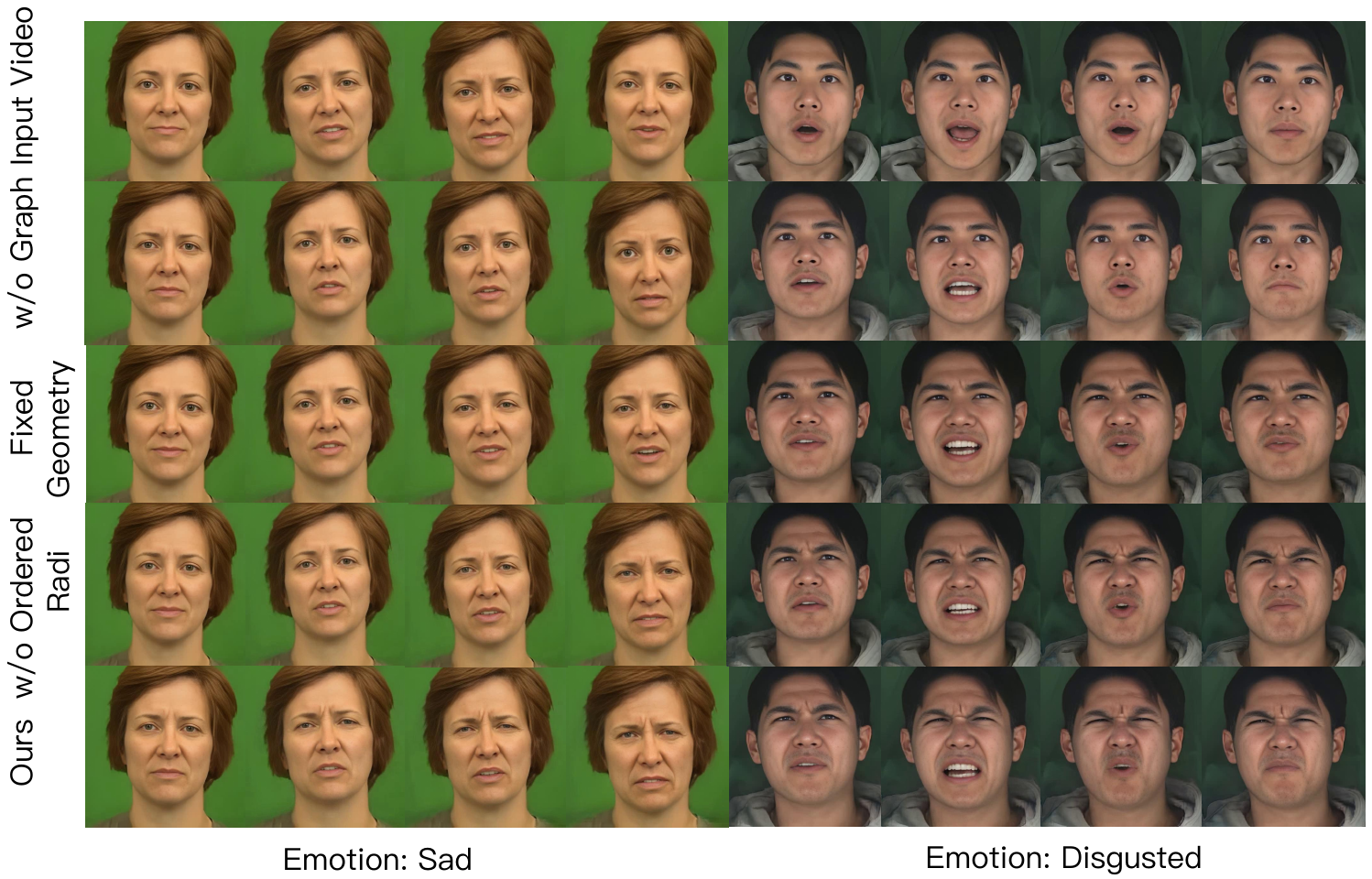}
\caption{Qualitative comparison of our \textit{full model} with the \textit{w/o graph}, \textit{Fixed Geometry}, and \textit{w/o Ordered Radii} variants. The \textit{full model} produces more pronounced facial expressions that convey the target emotions more clearly.}
   \label{fig:ablation_graph}
\end{figure}

\noindent\textbf{Effect of the Emotion Graphs.} 
We remove both the graph-guided conditioning correction and the graph supervision losses, while retaining reference aggregation and the base Connector. This variant, denoted as \textit{w/o graph}, is trained from scratch using the same training settings as the \textit{full model}.
As shown in Tab. \ref{tab:quantitative_comparison}, removing the graph mechanism reduces emotion accuracy from 64.42\% to 56.37\% on MEAD and from 63.00\% to 52.31\% on CREMA-D. The gains on both datasets support the effectiveness of incorporating structured emotion transitions into the conditioning signal.  These results indicate that reference aggregation and cross-modal prediction alone do not account for the full model's emotional accuracy.
The graph mechanism improves FVD on both datasets and FID on MEAD, with a slight increase in CREMA-D FID and small reductions in synchronization confidence. These results show that the gains in emotional accuracy are achieved while largely maintaining visual quality and audio--lip synchronization.
For emotion editing, accurately conveying the target emotion is the primary objective, alongside maintaining visual quality and speech-driven articulation. Our qualitative comparisons show clearer emotional expressions while retaining good visual quality and audio-lip synchronization, suggesting that the small metric degradations have a limited perceptual impact in the presented examples.  As shown in Fig. ~\ref{fig:ablation_graph}, compared with \textit{w/o graph}, the \textit{full model} conveys the target emotions through more distinct facial expressions, providing visual evidence consistent with the improvement in emotion accuracy.

\noindent\textbf{Effect of Learnable Graph Geometry.}
We freeze both emotion graphs at their regular initialization: neutral centers remain at the origin, category directions retain their regular-simplex configuration, and intensity radii are fixed at $0.5$, $1.0$, and $1.5$. The cross-modal mapping, conditioning projection, and Connector remain trainable, with the same loss definitions and weights as the \textit{full model}. We denote this variant as \textit{Fixed Geometry}.
As shown in Tab. \ref{tab:quantitative_comparison}, learning the graph geometry improves emotion accuracy from 56.55\% to 64.42\% on MEAD and from 45.13\% to 63.00\% on CREMA-D. \textit{Fixed Geometry} performs similarly to \textit{w/o graph} on MEAD but falls below it on CREMA-D (45.13\% versus 52.31\%). This suggests that a fixed regular structure can limit cross-dataset emotion transfer. Allowing category directions and intensity intervals to adapt during training provides a more effective organization of emotional states, with benefits that extend to the unseen dataset.
\textit{Fixed Geometry} nevertheless achieves lower FID and FVD, slightly higher synchronization confidence, and lower inference time on both datasets. These results reveal a trade-off between target-emotion accuracy and distributional similarity, rather than uniform gains across all metrics. For emotion editing, the substantial improvement in target-emotion recognition supports the value of learnable geometry. Consistent with these quantitative results, Fig. ~\ref{fig:ablation_graph} shows that the \textit{full model} conveys the target emotions through more distinct facial expressions than \textit{Fixed Geometry}.

\begin{figure}[t]
    \centering
    \includegraphics[width=0.5\textwidth]{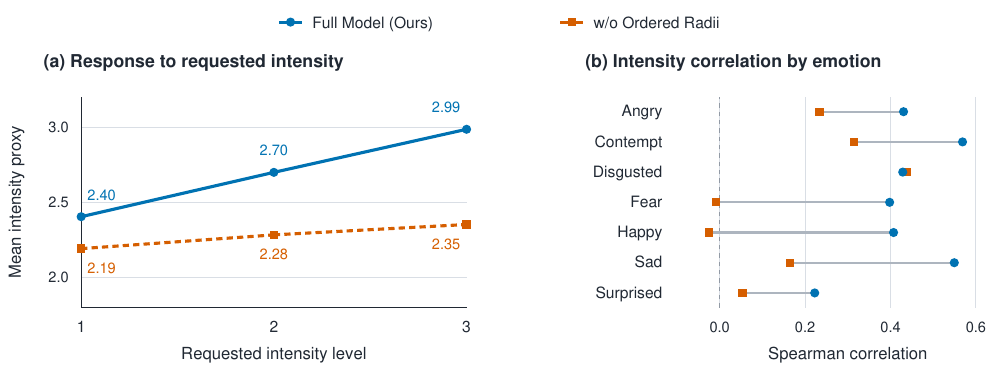}
    \caption{Effect of ordered radii on intensity control on MEAD. (a) Mean predicted intensity at each requested level. (b) Spearman correlation between requested levels and predicted intensity.}
    \label{fig:ordered_radii_quant}
\end{figure}

\begin{figure}[h]
  \centering
   \includegraphics[width=\linewidth]{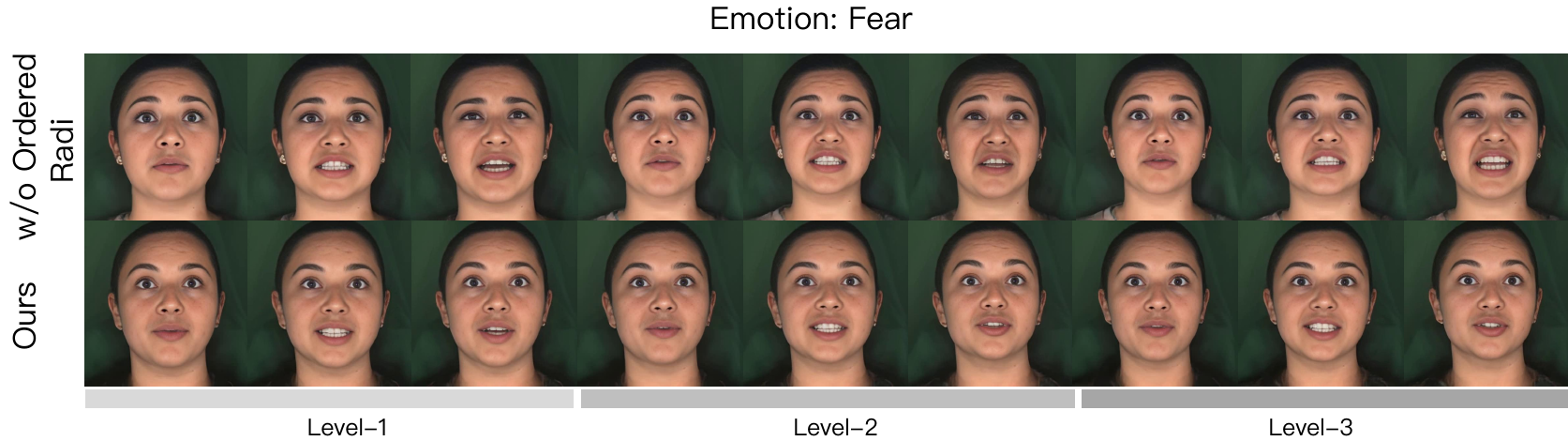}
\caption{Qualitative comparison across three emotion intensity levels. The \textit{w/o Ordered Radii} variant shows limited differentiation between levels, whereas \textit{full model} produces progressively stronger expressions while preserving the target emotion.}
   \label{fig:ablation_order}
\end{figure}

\noindent\textbf{Effect of Ordered Radii.}
We replace the cumulative positive increments in both graphs with independently learnable positive radii. The initial radii remain $0.5$, $1.0$, and $1.5$, but their ordering is no longer guaranteed during training. Category directions, cross-modal mapping, graph supervision, and the Connector are retained. This variant, denoted as \textit{w/o Ordered Radii}, isolates the effect of the ordered parameterization while preserving the initial graph geometry.
As shown in Tab.~\ref{tab:quantitative_comparison}, removing the ordering constraint reduces emotion accuracy from 64.42\% to 53.18\% on MEAD and from 63.00\% to 51.06\% on CREMA-D. These results suggest that organizing intensity levels provides a useful inductive bias for learning emotion-state transitions. Distributional similarity and synchronization show mixed changes, while inference times remain similar.
We further evaluate intensity control on the existing MEAD outputs from each variant using a shared intensity regressor for each emotion. The regressors use frozen EDTalk expression features and real MEAD training videos, with regularization selected on a held-out subset of the training identities. As shown in Fig.~\ref{fig:ordered_radii_quant} (a), the difference between mean scores at levels 3 and 1 increases from 0.16 to 0.59. Fig.~\ref{fig:ordered_radii_quant} (b) shows particularly pronounced correlation gains for fear, happy, and sad. Spearman correlation measures whether higher requested intensity levels correspond to higher predicted intensity scores. The overall correlation of the \textit{full model} shows a moderate positive association, which is substantially improved compared with \textit{w/o Ordered Radii}. The remaining inconsistencies may arise from variation in expression intensity within discrete dataset labels, and prediction errors of the learned intensity evaluator.
Fig.~\ref{fig:ablation_graph} also shows clearer target-emotion expression with the \textit{full model}. Across the illustrated levels in Fig.~\ref{fig:ablation_order}, \textit{w/o Ordered Radii} exhibits limited intensity variation, whereas the \textit{full model} produces progressively stronger expressions. Together, these results support ordered radii as a structural constraint that improves emotional distinctiveness and the correspondence between requested and generated intensity.
\begin{figure}[t]
    \centering
    \includegraphics[width=0.5\textwidth]{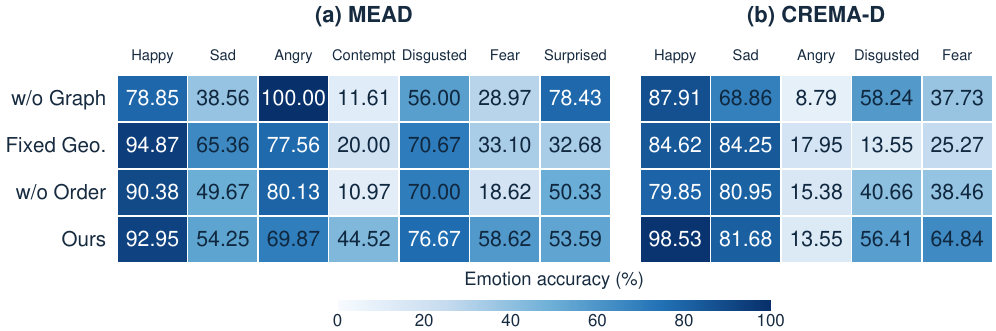}
    \caption{Per-emotion classification accuracy (\%) of \textit{full model} and its ablated variants on (a) MEAD and (b) CREMA-D.}
    \label{fig:ablation_emotion_heatmap}
\end{figure}

\noindent\textbf{Per-Emotion Analysis.}
Fig. \ref{fig:ablation_emotion_heatmap} reports per-emotion accuracy for the \textit{full model} and three ablated variants.
(1) On MEAD, the \textit{full model} improves five of the seven categories over \textit{w/o Graph}. The largest relative gains occur in contempt and fear, whose accuracies increase from 11.61\% to 44.52\% and from 28.97\% to 58.62\%, respectively. However, angry and surprised decrease from 100.00\% and 78.43\% to 69.87\% and 53.59\%, respectively. Graph-guided conditioning therefore redistributes category-level performance rather than uniformly improving every emotion. On CREMA-D, the \textit{full model} improves four of five categories, with fear increasing from 37.73\% to 64.84\%, while disgusted decreases slightly from 58.24\% to 56.41\%.
(2) Compared with \textit{Fixed Geometry}, the \textit{full model} achieves higher accuracy for contempt, fear, and surprised on MEAD, although the fixed configuration performs better for happy, sad, and angry. The limitations of fixed geometry become more apparent on CREMA-D, which is used exclusively for testing: disgusted accuracy increases from 13.55\% to 56.41\%, and fear accuracy rises from 25.27\% to 64.84\% when geometric deformation is enabled. A fixed regular structure imposes predefined relationships among emotion categories and uniformly spaced intensity levels, restricting how the graph can accommodate the modality-specific structure of observed emotion features. The substantial gains for disgusted and fear on CREMA-D suggest that this flexibility supports cross-dataset transfer, rather than merely improving recognition within the training domain.
(3) The \textit{full model} outperforms \textit{w/o Ordered Radii} in six of seven categories on MEAD and four of five categories on CREMA-D. On MEAD, fear improves from 18.62\% to 58.62\% and contempt from 10.97\% to 44.52\%. On CREMA-D, the main gains occur in happy, disgusted, and fear. These results suggest that ordered intensity organization benefits category recognition as well as the graded expression control examined in Fig. \ref{fig:ablation_order}. The category-level results and intensity comparisons provide complementary evidence: the former measures target-emotion recognition, whereas the latter illustrates differences between intensity levels.

\section{Limitations}
D-CMEG still exhibits category-specific difficulties in cross-dataset generalization. On CREMA-D, which is used exclusively for testing, angry accuracy remains below 18\% for the \textit{full model} and the evaluated ablations. Intensity calibration also remains imperfect: predicted intensity scores tend to overestimate low target levels despite improved correlation with requested intensity. This bias may reflect a combination of generation behavior, variation within discrete dataset annotations, and the limited calibration of the learned intensity evaluator on generated videos. Further perceptual evaluation is needed to distinguish these effects. Balancing emotional accuracy, intensity calibration, visual quality and synchronization remains an open challenge. 

\section{Conclusion}
\label{sec:conclusion}
We presented D-CMEG, a framework for talking head emotion editing based on deformable cross-modal emotion graphs. Coupled audio and visual graphs organize emotion categories and intensity levels, while node differences represent transitions between emotional states. Learnable category directions and ordered intensity radii adapt this structure to observed emotion representations, and a cross-modal mapping aligns corresponding graph states and transitions, whose displacements provide a structural correction to the audio condition for expression prediction. Experiments on MEAD and CREMA-D demonstrate improved emotion accuracy over competing methods, with qualitative results showing more distinctive expressions and clearer intensity progression. These findings highlight the value of explicitly organizing emotion relationships for expressive and controllable talking head editing.

\section*{LLM Usage Statement}
We used DeepSeek and Qwen to assist with minor refinements to the framework diagrams, improve the grammar and clarity of the manuscript, and help organize the experimental ideas. All resulting content was reviewed by the authors, who take full responsibility for the final manuscript.

{
    \small
    \bibliographystyle{ieeenat_fullname}
    \bibliography{main}
}


\end{document}